\documentclass[10pt,twocolumn,letterpaper]{article}

\usepackage[utf8]{inputenc}
\usepackage[T1]{fontenc}
\usepackage{times}
\usepackage{amsmath,amssymb}
\usepackage{booktabs}
\usepackage{graphicx}
\usepackage{hyperref}
\usepackage[top=1in, bottom=1in, left=0.6875in, right=0.6875in, columnsep=0.3125in]{geometry}
\usepackage{microtype}
\usepackage{fancyvrb}
\usepackage{tikz}
\usetikzlibrary{arrows.meta,positioning,shapes.geometric}

\hypersetup{
  colorlinks=true,
  linkcolor=blue!60!black,
  citecolor=green!50!black,
  urlcolor=blue!60!black
}

\title{\Large\textbf{Interpretable Multi-Modal 3D CAD Retrieval with\\Symmetric Chamfer Contour Reranking}}

\author{
  Yongfeng Li \quad Haotian Zhu \quad Nuoqi Zhou \quad Yi Zhang\thanks{Corresponding author: \texttt{yi.2.zhang@uconn.edu}.} \\
  Guangzhou Maritime University
}

\date{}

\begin{document}
\maketitle

\begin{abstract}
\noindent\textit{Boundary representations (B-Reps) are the standard data structure in industrial CAD systems, yet retrieving similar STEP (\texttt{.stp}/\texttt{.step}) parts in manufacturing workflows remains difficult when black-box neural embeddings obscure geometric reasoning or rely on proprietary geometry kernels. We present a two-stage, open-source retrieval system built on Open CASCADE and FAISS. In Stage~1 (V0.1), each CAD solid is decomposed into three interpretable modalities: a 72-dimensional rotation- and scale-invariant shape distribution vector (D2, D1, A3, and PCA eigenvalues), a 32-dimensional B-Rep machining and topology vector (analytic face counts/areas, fillet tori, and inner cylindrical holes), and a dual-mode oriented bounding box (OBB) size comparator supporting both scale-invariant proportion matching and strict physical tolerances. In Stage~2 (V0.2), a contour reranker samples 128 surface points from the STL mesh of the top-$N$ candidates, aligns pose via right-handed PCA, and refines scores using symmetric Chamfer distance. Across 50 benchmark queries under coarse category-proxy labels, expanding the library from 300 to 2,000 parts raises V0.1 Top-1 proxy accuracy from 0.82 to 0.98 and Top-5 from 0.98 to 1.00 with 9.11~ms mean latency. On the 561-part reproducibility artifact, balanced modality weighting raises Top-1 proxy accuracy to 0.86 (\texttt{MRR@10} = 0.9045), strict $\pm 20\%$ OBB filtering preserves 94\% query coverage while cutting V0.2 latency by 40\%, and B-Rep machining consistency reranking raises Top-5 proxy accuracy to 0.98 while cutting Top-5 inner-hole MAE by 62\% without GPU inference. We further document an 8-query blind-annotation calibration protocol (\texttt{L3}--\texttt{L0}) for future human-judged \texttt{nDCG@10} evaluation, providing a reproducible, commercial-friendly baseline for industrial CAD reuse.}
\end{abstract}

\begin{figure*}[t]
  \centering
  \resizebox{\textwidth}{!}{%
  \begin{tikzpicture}[
    node distance=0.45cm and 0.65cm,
    box/.style={draw, rounded corners=2pt, align=center, minimum height=0.85cm, inner sep=4pt, font=\small, fill=gray!5},
    stage/.style={draw, rounded corners=2pt, align=center, minimum height=0.85cm, inner sep=5pt, font=\small, fill=blue!6},
    rerank/.style={draw, rounded corners=2pt, align=center, minimum height=0.85cm, inner sep=5pt, font=\small, fill=orange!8},
    arr/.style={-{Stealth[scale=0.85]}, thick}
  ]
    \node[box] (step) {Input STEP\\(\texttt{.stp}/\texttt{.step})};
    \node[box, right=of step] (occ) {\texttt{cad\_core}\\Open CASCADE};
    \node[stage, above right=0.15cm and 0.65cm of occ] (shape) {Shape Vector (72D)\\D2, D1, A3, PCA};
    \node[stage, right=0.65cm of occ] (feat) {B-Rep Feature (32D)\\Faces, Holes, Fillets};
    \node[stage, below right=0.15cm and 0.65cm of occ] (size) {OBB Size Mode\\Strict $\pm\%$ / Ratio};

    \node[stage, right=0.7cm of feat] (faiss) {FAISS Union Recall\\+ Weighted Fusion (V0.1)};
    \node[rerank, right=0.65cm of faiss] (v02) {Contour Reranker (V0.2)\\128-pt PCA + Chamfer};
    \node[box, right=0.65cm of v02] (out) {Top-$k$ Results\\+ 3D Diff UI};

    \draw[arr] (step) -- (occ);
    \draw[arr] (occ) |- (shape);
    \draw[arr] (occ) -- (feat);
    \draw[arr] (occ) |- (size);
    \draw[arr] (shape) -| (faiss);
    \draw[arr] (feat) -- (faiss);
    \draw[arr] (size) -| (faiss);
    \draw[arr] (faiss) -- (v02);
    \draw[arr] (v02) -- (out);
  \end{tikzpicture}%
  }
  \caption{Overview of the two-stage CAD retrieval pipeline. Stage~1 (V0.1) extracts decoupled Shape, B-Rep Feature, and OBB Size descriptors using Open CASCADE and performs two-branch FAISS union recall. Stage~2 (V0.2) optionally refines top candidates via 128-point PCA alignment and symmetric Chamfer distance without GPU inference.}
  \label{fig:pipeline}
\end{figure*}
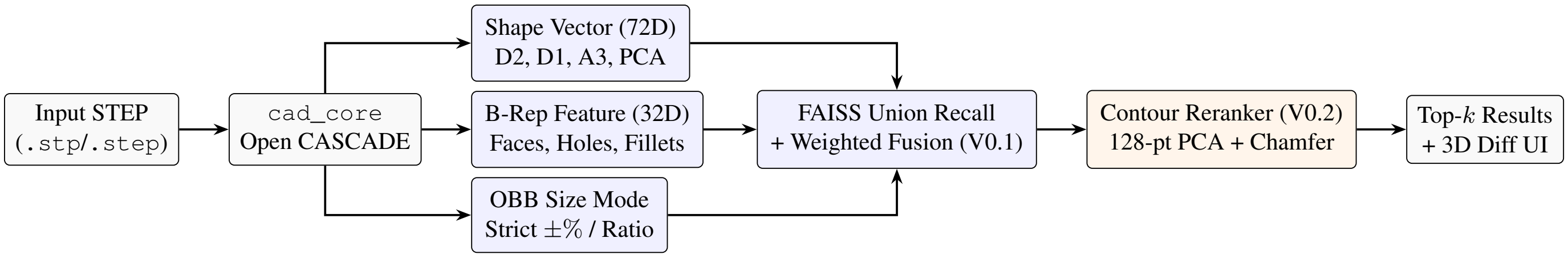

\section{Introduction}

Boundary representations (B-Reps) form the native modeling foundation of modern Computer-Aided Design (CAD), representing watertight 3D solids through trimmed parametric surfaces and explicit topological connectivity~\cite{iso10303,lambourne2021brepnet}. In manufacturing engineering, searching existing STEP (\texttt{.stp}/\texttt{.step}) part libraries allows teams to reuse validated tooling, standardize components, and avoid duplicate design effort.

Recent neural architectures operating directly on B-Reps—such as UV-Net~\cite{jayaraman2021uvnet} and BRepNet~\cite{lambourne2021brepnet}—demonstrate strong accuracy on supervised segmentation and classification benchmarks. However, deploying purely learned embeddings in industrial CAD search faces two practical barriers. First, many academic pipelines rely on specialized labeled datasets, GPU inference, or commercial geometry kernels. Second, collapsing a solid into a single opaque embedding prevents an engineer from inspecting why two parts match or enforcing hard physical constraints (such as millimeter bounding-box tolerances or inner hole counts) at query time. Conversely, classical point-cloud or mesh histograms discard exact B-Rep analytic surface and machining semantics.

We bridge this gap with a two-stage, open-source retrieval system built entirely on Open CASCADE (\texttt{cadquery-ocp})~\cite{opencascade2024,cadquery2024} and FAISS~\cite{johnson2019billion} (Figure~\ref{fig:pipeline}). In Stage~1 (V0.1), we extract three orthogonal, interpretable modalities: a 72-dimensional global shape vector, a 32-dimensional B-Rep machining and topology vector, and a dual-mode oriented bounding box (OBB)~\cite{gottschalk1996obbtree} size comparator. In Stage~2 (V0.2), a contour reranker samples 128 points from each candidate's STL mesh, normalizes pose via right-handed principal component analysis (PCA)~\cite{jolliffe2002pca}, and refines top-$N$ candidates using symmetric Chamfer distance~\cite{fan2017point}.

Our contributions are three-fold:
\begin{itemize}
  \item \textbf{Interpretable B-Rep + Shape Indexing (V0.1):} An open-source, commercial-friendly STEP pipeline that separates global geometry, local B-Rep machining features, and physical size into independently weighted modalities.
  \item \textbf{Training-Free Contour Reranking (V0.2):} A PCA-normalized symmetric Chamfer reranker that refines top candidates on CPU in $\sim$20~ms with SHA-256 cache integrity validation.
  \item \textbf{Reproducible Benchmarks \& Blind Protocol:} Latency distributions, hyperparameter sweeps, per-modality ablations (\texttt{Top-1}, \texttt{Top-5}, \texttt{MRR@10}), storage accounting toward 100k parts, and an 8-query blind-annotation protocol (\texttt{L3}--\texttt{L0}).
\end{itemize}

\section{Related Work}

\paragraph{Classical 3D Shape Descriptors.}
Global geometric histograms summarize 3D surfaces into compact, rigid-transformation-invariant signatures. Osada et al.~\cite{osada2002shape} introduced shape distributions (D2 pairwise distances, D1 radial distances, and A3 triplet angles) for mesh comparison. While fast and training-free, global histograms omit native B-Rep face types and topological hole structures. We retain D2/D1/A3 alongside PCA eigenvalues and aspect ratios as our 72-D shape modality, pairing it with explicit B-Rep descriptors.

\paragraph{Deep Learning on B-Rep Models.}
To exploit exact CAD geometry, UV-Net~\cite{jayaraman2021uvnet} samples 2D/1D UV parameter grids on faces and edges and propagates features across a face-adjacency graph. BRepNet~\cite{lambourne2021brepnet} instead defines topological message-passing kernels anchored on oriented coedges. Both achieve high accuracy on curated datasets, yet require GPU training and produce monolithic embeddings. Our system decouples descriptor extraction from indexing so learned B-Rep embeddings can plug in without altering the API or size-filtering logic; we also verify a BRepNet face-set distance pipeline in Section~\ref{sec:brepnet}.

\paragraph{Point-Set Reranking and Vector Search.}
Symmetric Chamfer distance~\cite{fan2017point} measures fine geometric alignment between 3D point clouds, but evaluating it exhaustively across large libraries is too slow for interactive search. We therefore restrict Chamfer scoring to the top candidates recalled by two-branch FAISS \texttt{IndexFlatIP} search~\cite{johnson2019billion}. Table~\ref{tab:related_work} contrasts our design with prior paradigms.

\begin{table}[t]
  \centering
  \caption{Comparison of 3D CAD retrieval paradigms.}
  \label{tab:related_work}
  \resizebox{\columnwidth}{!}{%
  \begin{tabular}{lcccc}
    \toprule
    Method Family & Native B-Rep & Interpretable & Size Filter & GPU Free \\
    \midrule
    Shape Distributions~\cite{osada2002shape} & No & Partial & No & Yes \\
    UV-Net / BRepNet~\cite{jayaraman2021uvnet,lambourne2021brepnet} & Yes & No & No & No \\
    \textbf{Ours (V0.1 + V0.2)} & \textbf{Yes} & \textbf{Yes} & \textbf{Yes} & \textbf{Yes} \\
    \bottomrule
  \end{tabular}%
  }
\end{table}

\section{Method}

\subsection{Native B-Rep and Mesh Extraction}
Given an input STEP file, \texttt{cad\_core} constructs the B-Rep solid using Open CASCADE (\texttt{cadquery-ocp})~\cite{opencascade2024,cadquery2024}. From \texttt{Bnd\_OBB} and \texttt{BRepGProp}, we extract sorted principal OBB dimensions $[L, M, S]$ ($L \ge M \ge S$)~\cite{gottschalk1996obbtree}, volume $V$, surface area $A$, fill ratio $V / (L \cdot M \cdot S)$ clipped to $[0,1]$, and sphericity $\psi = (36\pi V^2)^{1/3}/A$~\cite{wadell1935volume}. Each B-Rep face is classified into seven analytic types (\texttt{PLANE}, \texttt{CYLINDER}, \texttt{CONE}, \texttt{TORUS}, \texttt{SPHERE}, \texttt{BSPLINE}, and \texttt{other}). Crucially, inner holes are distinguished from convex cylindrical bosses via Open CASCADE's topological \texttt{REVERSED} face orientation flag. We also triangulate each solid with \texttt{BRepMesh\_IncrementalMesh} (linear deflection 0.02, angular deflection 0.35) to export an STL mesh and a four-view Matplotlib thumbnail~\cite{hunter2007matplotlib}.

\subsection{V0.1 Multi-Modal Coarse Retrieval}
V0.1 encodes each part into three independently scored modalities (exact bin edges and block weights are detailed in Appendix~\ref{app:impl}):
\begin{itemize}
  \item \textbf{Shape (72-D):} 1,024 surface points (seed \texttt{20261201}) are centroid-centered and RMS-radius normalized, producing a 32-bin D2 histogram (4,096 pairs), 16-bin D1 histogram, 16-bin A3 histogram (2,048 triplets)~\cite{osada2002shape}, and an 8-D global block (3 normalized PCA eigenvalues~\cite{jolliffe2002pca}, $\log(1+L/M)/3$, $\log(1+M/S)/3$, fill ratio, $\psi$, and $S/L$).
  \item \textbf{Feature (32-D):} Five weighted blocks (Table~\ref{tab:feature_32d}) capturing 7 analytic face-count fractions, 7 face-area fractions, 6 log-scaled topology counts, 6 cylinder-radius statistics (including inner-hole fraction), and a 6-bin relative-radius histogram over $[0, 0.6]$.
  \item \textbf{Size:} A dual-mode OBB comparator. \emph{Strict} mode rejects candidates exceeding a relative tolerance $|c_i - q_i| / \max(q_i, 10^{-6}) > \mathrm{tol}$ and scores survivors by exponential OBB and volume agreement; \emph{scale-invariant} mode scores the 5-vector $[\log(1+L/M), \log(1+M/S), 2\cdot\mathrm{fill}, 1.5(M/L), 1.5(S/L)]$.
\end{itemize}

\begin{table}[t]
  \centering
  \caption{Breakdown of the 32-D B-Rep machining and topology vector.}
  \label{tab:feature_32d}
  \resizebox{\columnwidth}{!}{%
  \begin{tabular}{lcp{5.2cm}c}
    \toprule
    Sub-Group & Dim. & Extracted Quantities & Weight \\
    \midrule
    Face Counts & 7 & Analytic type fractions & 0.35 \\
    Face Areas & 7 & Surface-area ratios per type & 0.35 \\
    Topology & 6 & Log face/edge/solid/cyl/torus counts & 0.25 \\
    Cylinder Stats & 6 & Distinct radii, $r_{\max,\min,\mathrm{med}}/L$, inner frac. & 0.25 \\
    Radius Hist. & 6 & $\mathrm{Radius}/L$ in 6 bins over $[0, 0.6]$ & 0.20 \\
    \bottomrule
  \end{tabular}%
  }
\end{table}

Normalized float32 vectors $\mathbf{v}_s \in \mathbb{R}^{72}$ and $\mathbf{v}_f \in \mathbb{R}^{32}$ are indexed in separate FAISS \texttt{IndexFlatIP} indexes~\cite{johnson2019billion}. At query time, each branch retrieves $K_{\mathrm{rec}} = \min(N, \max(10\cdot k, 250))$ neighbors for a Top-$k$ request, and their union is evaluated so candidates strong in one modality are not zero-penalized. With normalized weights $(w_s, w_f, w_z)$ summing to 1, the V0.1 score is:
\begin{equation}
  s_{\mathrm{V0.1}}(q, c) = w_s \langle \mathbf{v}_{s,q}, \mathbf{v}_{s,c} \rangle + w_f \langle \mathbf{v}_{f,q}, \mathbf{v}_{f,c} \rangle + w_z\, s_{\mathrm{size}}(q, c),
\end{equation}
with ties broken deterministically by ascending part identifier.

\subsection{V0.2 Symmetric Chamfer Contour Reranking}
Global histograms can conflate distinct silhouettes that share similar distance distributions. When V0.2 is enabled, the top-30 fused candidates (or top-$N$ in benchmark mode) are refined geometrically. Using \texttt{trimesh.sample\_surface}~\cite{dawson2019trimesh} (seed \texttt{1701}), we sample $N_p = 128$ surface points per mesh, translate to the centroid, and scale by maximum radius. We compute PCA eigenvectors ordered by descending eigenvalue and enforce right-handedness. To resolve axis-sign ambiguity without admitting mirror reflections, we enumerate the four proper-rotation sign combinations ($\det = +1$) and take the minimum symmetric Chamfer distance~\cite{fan2017point}:
\begin{equation}
\begin{aligned}
  d_{\mathrm{CD}}(P_q, P_c) &= \frac{1}{2} \Bigg( \frac{1}{|P_q|} \sum_{x \in P_q} \min_{y \in P_c} \|x - y\|_2 \\
  &\quad + \frac{1}{|P_c|} \sum_{y \in P_c} \min_{x \in P_q} \|y - x\|_2 \Bigg).
\end{aligned}
\end{equation}
We map $d_{\mathrm{CD}}$ to $s_{\mathrm{geo}} = \exp(-d_{\mathrm{CD}} / \tau)$ with $\tau = 0.5$ and fuse with geometry weight $w_g = 0.25$:
\begin{equation}
  s_{\mathrm{V0.2}} = (1 - w_g)\, s_{\mathrm{V0.1}} + w_g\, s_{\mathrm{geo}}.
\end{equation}
Pre-computed clouds ($N \times 128 \times 3$) are stored alongside a SHA-256 manifest~\cite{nist2015sha} of every source STL and verified at server startup.

\section{System Implementation}

The platform runs as a FastAPI~\cite{ramirez2024fastapi} service (\texttt{/api/search}, \texttt{/api/search\_upload}, \texttt{/api/parts}, \texttt{/api/stats}) paired with a zero-build offline Three.js~\cite{threejs2024} frontend. Engineers drag and drop a \texttt{.stp} model, tune Shape/Feature/Size sliders in real time, switch between V0.1 and V0.2, and inspect side-by-side 3D viewports alongside quantified geometric diffs ($\Delta L/\Delta M/\Delta S$, volume/area ratios, and face/hole/fillet deltas). All index artifacts, STL meshes, and thumbnails are served locally without proprietary CAD-viewer dependencies; module mappings and REST contracts are detailed in Appendix~\ref{app:impl}.

\section{Experiments}

\subsection{Datasets, Corpus Complexity, and Blind Protocol}
\begin{figure*}[t]
  \centering
  \includegraphics[width=0.95\textwidth]{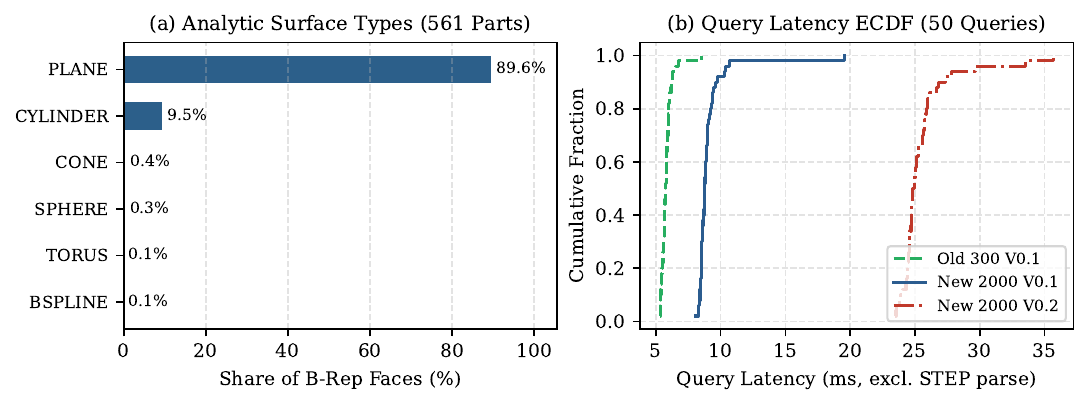}
  \caption{(a) Analytic B-Rep face-type distribution across the 561-part corpus (15,666 faces total). (b) Empirical cumulative distribution function (ECDF) of per-query latency across 50 benchmark queries on the 300-part and 2,000-part libraries.}
  \label{fig:corpus_latency}
\end{figure*}

We evaluate retrieval on a 50-query benchmark across three stratified corpus configurations: an earlier 300-part library, a self-contained 561-part public artifact (61 debug / 300 algorithm-experiment / 200 evaluation), and an expanded 2,000-part library (with a 2,261-file SHA audit confirming zero evaluation leakage). Across the 561-part corpus, face counts range from 4 to 56 (median 27, mean 27.9), dominated by planar (89.6\%) and cylindrical (9.5\%) analytic faces alongside conical (0.4\%), spherical (0.3\%), toroidal (0.1\%), and B-spline (0.1\%) surfaces (Figure~\ref{fig:corpus_latency}a). Because full human-judged engineering relevance labels are still being collected, quantitative metrics report \emph{coarse category-proxy accuracy} (Top-1, Top-5, and \texttt{MRR@10} same-family rate). Latency covers feature lookup, FAISS recall, fusion, and contour reranking, excluding initial STEP parsing.

\begin{figure}[t]
  \centering
  \includegraphics[width=\columnwidth]{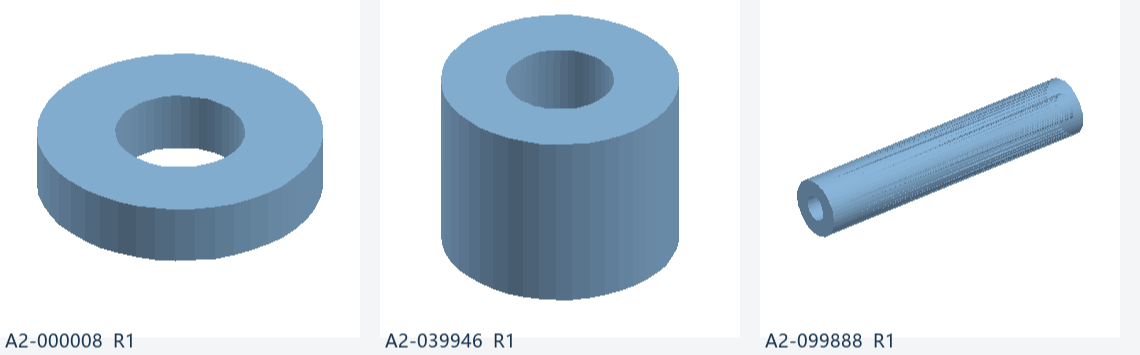}
  \caption{Example multi-view inspection of ring-sleeve CAD parts used in the blind-annotation calibration workflow.}
  \label{fig:ring_sleeve}
\end{figure}

To establish formal \texttt{nDCG@10}~\cite{jarvelin2002cumulated} ground truth, we constructed an 8-query blind-annotation calibration workbook. Each query pools 20--28 candidates across four sources (Table~\ref{tab:cal_pool}), graded independently by two annotators on a 4-level engineering substitutability scale (Table~\ref{tab:grades}) using visual renderings (such as the ring-sleeve inspection examples in Figure~\ref{fig:ring_sleeve}) and geometric metadata without revealing system ranks or category labels.

\begin{table}[t]
  \centering
  \caption{Four-level engineering substitutability grading scale.}
  \label{tab:grades}
  \resizebox{\columnwidth}{!}{%
  \begin{tabular}{cll}
    \toprule
    Grade & Label & Engineering Criterion \\
    \midrule
    \texttt{L3} & Family-Replaceable & Same family/structure; radius ratio $\le 1.25$ \\
    \texttt{L2} & Structurally Similar & Structural diff or 15\%--50\% proportion diff \\
    \texttt{L1} & Silhouette Similar & Similar contour/proportion, distinct features \\
    \texttt{L0} & Dissimilar & Does not satisfy \texttt{L1}--\texttt{L3} \\
    \texttt{?}  & Arbitration & Unclear boundary; routed to third-party review \\
    \bottomrule
  \end{tabular}%
  }
\end{table}

\begin{table}[t]
  \centering
  \caption{Candidate pool breakdown for the 8-query blind calibration workbook.}
  \label{tab:cal_pool}
  \resizebox{\columnwidth}{!}{%
  \begin{tabular}{lccccc}
    \toprule
    Query ID & Total & Old 300 V0.1 & New 2000 V0.1 & New 2000 V0.2 & Random \\
    \midrule
    \texttt{00031561} & 25 & 10 & 9  & 1 & 5 \\
    \texttt{00009229} & 26 & 10 & 9  & 2 & 5 \\
    \texttt{00074054} & 23 & 10 & 8  & 0 & 5 \\
    \texttt{00094910} & 24 & 10 & 8  & 1 & 5 \\
    \texttt{00010632} & 24 & 10 & 8  & 1 & 5 \\
    \texttt{00025919} & 20 & 10 & 5  & 0 & 5 \\
    \texttt{00036396} & 26 & 10 & 10 & 1 & 5 \\
    \texttt{00048733} & 28 & 10 & 9  & 4 & 5 \\
    \bottomrule
  \end{tabular}%
  }
\end{table}

\subsection{Main Results and Latency Analysis}
Table~\ref{tab:three_way} and Figure~\ref{fig:corpus_latency}b summarize the three-way comparison on 50 queries. Expanding the candidate library from 300 to 2,000 parts raises V0.1 Top-1 proxy accuracy from 0.82 to 0.98 and Top-5 from 0.98 to 1.00, while mean CPU latency increases modestly from 5.84~ms (median 5.78~ms, max 8.55~ms) to 9.11~ms (median 8.79~ms, max 19.56~ms). Enabling V0.2 maintains 0.98 Top-1 and 1.00 Top-5 proxy accuracy at 25.53~ms mean latency (median 24.90~ms, P95: 28.86~ms, max 35.73~ms).

In a separate 50-query Top-10 reranking comparison on the 561-part artifact ($N_p = 128$, $\tau=0.5$, $w_g=0.25$, ignoring size), V0.2 matches V0.1 at 0.84 Top-1 proxy accuracy and moves Top-5 from 0.96 to 0.98 (a one-query gain in fifty; exact McNemar $p=1.0$), adding 20.08~ms on average (estimated total: 29.30~ms).

\begin{table}[t]
  \centering
  \caption{Three-way comparison on 50 queries (coarse category-proxy accuracy, excluding STEP parsing).}
  \label{tab:three_way}
  \resizebox{\columnwidth}{!}{%
  \begin{tabular}{lccccc}
    \toprule
    Configuration & Pool & Top-1 & Top-5 & Mean (ms) & P95 (ms) \\
    \midrule
    Old 300-Part V0.1  & 300   & 0.82 & 0.98 & 5.84  & 6.44  \\
    New 2000-Part V0.1 & 2,000 & 0.98 & 1.00 & 9.11  & 10.32 \\
    New 2000-Part V0.2 & 2,000 & 0.98 & 1.00 & 25.53 & 28.86 \\
    \bottomrule
  \end{tabular}%
  }
\end{table}

\subsection{Sensitivity Sweep and Per-Modality Ablation}
\begin{figure*}[t]
  \centering
  \includegraphics[width=0.95\textwidth]{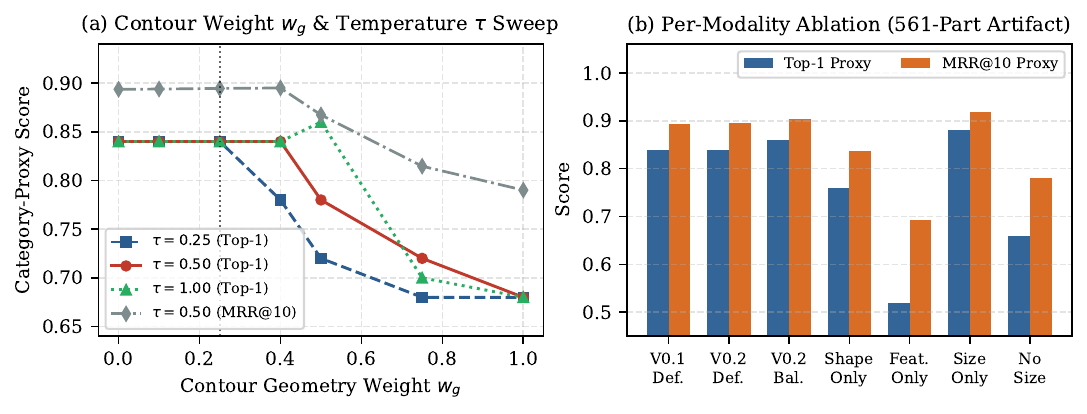}
  \caption{(a) Sensitivity of V0.2 category-proxy accuracy to contour geometry weight $w_g$ and temperature $\tau$. (b) Per-modality ablation comparing Top-1 and \texttt{MRR@10} across seven weight configurations on the 561-part artifact.}
  \label{fig:ablation_sweep}
\end{figure*}

We next examine the sensitivity of V0.2 reranking and the contribution of each modality on the 561-part artifact (50 queries, scale-invariant mode, self excluded). Unlike the archived Windows~11 runs in Table~\ref{tab:three_way} and Table~\ref{tab:a5}, Tables~\ref{tab:ablation}--\ref{tab:brep_rerank} were measured in single warmed-up CPU sessions on macOS; latencies are directly comparable within each table rather than across hosts. Figure~\ref{fig:ablation_sweep}a sweeps contour geometry weight $w_g \in [0, 1]$ across temperatures $\tau \in \{0.25, 0.50, 1.00\}$. At $\tau = 0.50$, keeping $w_g \in [0.10, 0.40]$ gently improves \texttt{MRR@10} from 0.8937 ($w_g=0$) to 0.8950 ($w_g=0.40$) while preserving 0.84 Top-1. Pushing $w_g \ge 0.50$ causes Top-1 to fall (0.78 at $w_g=0.50$, 0.68 at $w_g=1.00$), showing why surface contour distance should refine rather than replace B-Rep and OBB matching.

Table~\ref{tab:ablation} and Figure~\ref{fig:ablation_sweep}b isolate individual modalities:
\begin{itemize}
  \item \textbf{Size dominates family separation:} Size-only achieves 0.88 Top-1 (\texttt{MRR@10} = 0.9173), while removing Size drops Top-1 from 0.84 to 0.66.
  \item \textbf{Balanced weights beat default:} Equalizing weights $(1/3, 1/3, 1/3)$ improves Top-1 from 0.84 to 0.86 (\texttt{MRR@10} = 0.9045).
  \item \textbf{Feature and Shape play complementary roles:} Feature-only scores 0.52 Top-1 but 0.94 Top-5, serving as a local discriminator; Shape-only achieves the highest Top-5 (0.98) due to rigid invariance.
\end{itemize}

\begin{table}[t]
  \centering
  \caption{Per-modality ablation on the 561-part artifact (50 queries, warmed up, median/P95 latency).}
  \label{tab:ablation}
  \resizebox{\columnwidth}{!}{%
  \begin{tabular}{lcccccc}
    \toprule
    Configuration & Weights (S/F/Z) & Top-1 & Top-5 & MRR@10 & Med (ms) & P95 (ms) \\
    \midrule
    V0.1, default      & 0.50 / 0.30 / 0.20 & 0.84 & 0.96 & 0.8937 & 8.97  & 9.27  \\
    V0.2, default      & 0.50 / 0.30 / 0.20 & 0.84 & 0.96 & 0.8945 & 23.96 & 24.90 \\
    V0.2, balanced     & 0.33 / 0.33 / 0.33 & 0.86 & 0.96 & 0.9045 & 23.60 & 24.34 \\
    V0.2, shape only   & 1.00 / 0.00 / 0.00 & 0.76 & 0.98 & 0.8373 & 23.56 & 24.66 \\
    V0.2, feature only & 0.00 / 1.00 / 0.00 & 0.52 & 0.94 & 0.6919 & 24.25 & 25.04 \\
    V0.2, size only    & 0.00 / 0.00 / 1.00 & 0.88 & 0.96 & 0.9173 & 23.98 & 24.96 \\
    V0.2, no size      & 0.50 / 0.50 / 0.00 & 0.66 & 0.96 & 0.7813 & 23.79 & 24.72 \\
    \bottomrule
  \end{tabular}%
  }
\end{table}

\subsection{Strict Physical Size Tolerance Ablation}
\begin{figure*}[t]
  \centering
  \includegraphics[width=0.95\textwidth]{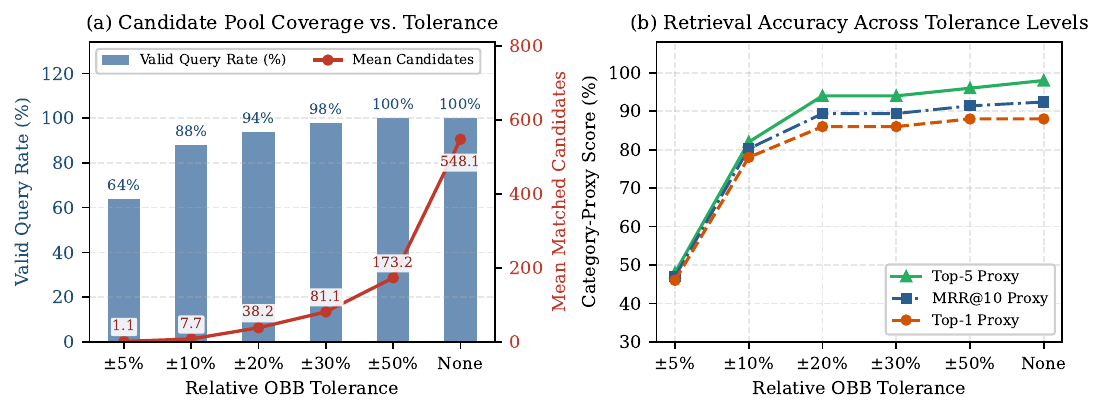}
  \caption{(a) Valid query coverage rate and mean matched candidate pool size under strict OBB tolerances. (b) Overall Top-1, Top-5, and \texttt{MRR@10} category-proxy scores across tolerance thresholds on the 561-part artifact.}
  \label{fig:strict_size}
\end{figure*}

Industrial part selection often requires strict dimensional tolerances alongside geometric similarity. We evaluate \emph{strict} size mode under relative OBB tolerances $\mathrm{tol} \in \{\pm 5\%, \pm 10\%, \pm 20\%, \pm 30\%, \pm 50\%, \mathrm{None}\}$ on the 561-part artifact (50 queries, V0.2, self excluded). Table~\ref{tab:strict_size} and Figure~\ref{fig:strict_size} report query coverage (fraction of queries returning at least one candidate), mean matched pool size, overall category-proxy metrics (counting empty-pool queries as misses), mean Top-5 relative OBB error, and median latency.

Tightening tolerance to $\pm 5\%$ enforces an average Top-5 OBB error of 3.56\% and cuts median query latency to 2.35~ms, yet leaves 36\% of queries with an empty candidate pool ($0.46$ overall Top-1). Relaxing to $\pm 20\%$ restores 94\% valid query coverage and achieves 0.86 Top-1 (\texttt{MRR@10} = 0.8940) while filtering the candidate pool from 548.1 to 38.2 parts, lowering V0.2 latency by 40\% relative to unfiltered search (13.81~ms vs.\ 23.10~ms).

\begin{table}[t]
  \centering
  \caption{Strict size-mode tolerance ablation on the 561-part artifact (50 queries, V0.2; empty-pool queries count as misses).}
  \label{tab:strict_size}
  \resizebox{\columnwidth}{!}{%
  \begin{tabular}{lccccccc}
    \toprule
    Tolerance & Valid (\%) & Avg. Pool & Top-1 & Top-5 & MRR@10 & OBB Err@5 (\%) & Med (ms) \\
    \midrule
    $\pm 5\%$  & 64  & 1.1   & 0.46 & 0.48 & 0.4700 & 3.56  & 2.35  \\
    $\pm 10\%$ & 88  & 7.7   & 0.78 & 0.82 & 0.8025 & 6.96  & 4.52  \\
    $\pm 20\%$ & 94  & 38.2  & 0.86 & 0.94 & 0.8940 & 11.61 & 13.81 \\
    $\pm 30\%$ & 98  & 81.1  & 0.86 & 0.94 & 0.8940 & 14.24 & 17.05 \\
    $\pm 50\%$ & 100 & 173.2 & 0.88 & 0.96 & 0.9140 & 15.49 & 18.59 \\
    None       & 100 & 548.1 & 0.88 & 0.98 & 0.9240 & 17.77 & 23.10 \\
    \bottomrule
  \end{tabular}%
  }
\end{table}

\subsection{B-Rep Machining Consistency Reranking}
While V0.2 aligns outer mesh silhouettes via Chamfer distance, it ignores discrete machining differences such as inner holes and cylindrical bosses. We test a lightweight B-Rep machining consistency term added onto the top-30 V0.2 candidates:
\begin{equation}
  s_{\mathrm{brep}} = 0.50\, e^{-0.35|\Delta h|} + 0.30\, e^{-0.20|\Delta f|} + 0.20\, e^{-0.18|\Delta c|},
\end{equation}
where $\Delta h$, $\Delta f$, and $\Delta c$ denote the absolute differences in inner cylindrical holes, fillet tori, and total cylindrical faces between query and candidate, fused as $(1 - \beta)\, s_{\mathrm{V0.2}} + \beta\, s_{\mathrm{brep}}$.

Table~\ref{tab:brep_rerank} compares single-feature and joint variants against V0.1 and V0.2. Adding cylinder consistency ($\beta = 0.10$) raises Top-5 proxy accuracy from 0.96 to 0.98 and lifts \texttt{MRR@10} from 0.8945 to 0.8990 while reducing Top-5 cylinder-count MAE by 58\% ($1.424 \to 0.592$). Joint B-Rep reranking ($\beta = 0.10$) cuts Top-5 inner-hole MAE by 62\% ($0.972 \to 0.372$) and modifies 96\% of Top-5 lists with virtually zero latency cost (24.07~ms vs.\ 23.95~ms). Fillet-only reranking leaves rankings unchanged because torus faces account for only 0.1\% of the corpus (Figure~\ref{fig:corpus_latency}a).

\begin{table}[t]
  \centering
  \caption{B-Rep local machining feature reranking on top of V0.2 (561-part artifact, 50 queries). \texttt{MAE\_Hole@5} and \texttt{MAE\_Cyl@5} measure Top-5 count discrepancies; \texttt{Chg@5} is Top-5 list change rate vs.\ V0.2.}
  \label{tab:brep_rerank}
  \resizebox{\columnwidth}{!}{%
  \begin{tabular}{lccccccc}
    \toprule
    Configuration & Top-1 & Top-5 & MRR@10 & MAE\_Hole@5 & MAE\_Cyl@5 & Chg@5 & Med (ms) \\
    \midrule
    V0.1 (FAISS baseline)       & 0.84 & 0.96 & 0.8937 & 0.928 & 1.348 & 84\% & 9.09  \\
    V0.2 (Contour rerank)       & 0.84 & 0.96 & 0.8945 & 0.972 & 1.424 & 0\%  & 23.95 \\
    V0.2 + Hole ($\beta=0.10$)  & 0.82 & 0.98 & 0.8817 & 0.216 & 0.876 & 96\% & 24.12 \\
    V0.2 + Fillet ($\beta=0.10$)& 0.84 & 0.96 & 0.8945 & 0.972 & 1.424 & 0\%  & 24.00 \\
    V0.2 + Cyl. ($\beta=0.10$)  & 0.84 & 0.98 & 0.8990 & 0.576 & 0.592 & 98\% & 24.03 \\
    V0.2 + Joint ($\beta=0.05$) & 0.84 & 0.98 & 0.8950 & 0.624 & 1.104 & 90\% & 23.97 \\
    V0.2 + Joint ($\beta=0.10$) & 0.84 & 0.98 & 0.8950 & 0.372 & 0.908 & 96\% & 24.07 \\
    V0.2 + Joint ($\beta=0.15$) & 0.84 & 0.98 & 0.8917 & 0.248 & 0.780 & 98\% & 24.24 \\
    V0.2 + Joint ($\beta=0.20$) & 0.84 & 0.98 & 0.8917 & 0.164 & 0.672 & 98\% & 23.99 \\
    \bottomrule
  \end{tabular}%
  }
\end{table}

\subsection{Qualitative Retrieval Analysis}
\begin{figure*}[t]
  \centering
  \includegraphics[width=0.92\textwidth]{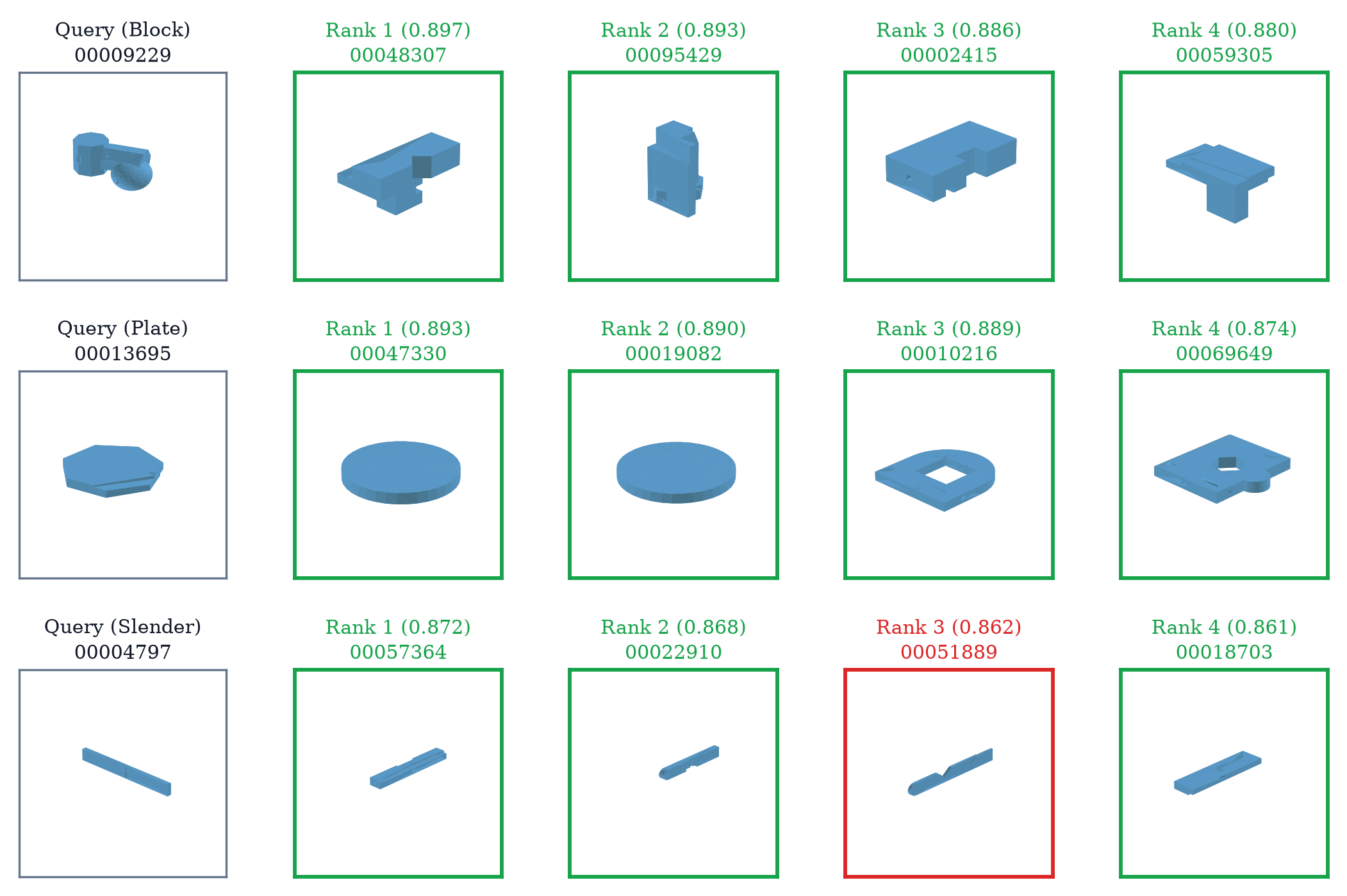}
  \caption{Qualitative V0.2 Top-4 retrieval examples across Block (\texttt{00009229}), Plate/Sheet (\texttt{00013695}), and Slender/Shaft (\texttt{00004797}) queries. Green borders denote coarse category-proxy matches; red borders indicate differing coarse labels despite close geometric silhouette (\texttt{00051889}).}
  \label{fig:qualitative}
\end{figure*}

Figure~\ref{fig:qualitative} displays V0.2 Top-4 retrieved parts for three representative queries (\emph{Block} \texttt{00009229}, \emph{Plate / Sheet} \texttt{00013695}, and \emph{Slender / Shaft} \texttt{00004797}). On \texttt{00009229} and \texttt{00013695}, all top-4 candidates belong to the query's structural family and preserve geometric proportions. On \texttt{00004797}, Rank~3 (\texttt{00051889}, score 0.862) is visually an elongated slotted bar closely matching the query silhouette even though its coarse dataset label differs—highlighting why graded \texttt{L3}--\texttt{L0} human annotations are necessary beyond binary category-proxy labels.

\subsection{B-Rep Face-Set Self-Retrieval Sanity Check}
\label{sec:brepnet}
To prepare for future Phase~2/3 learned B-Rep backbones, we implemented a standalone verification pipeline for BRepNet~\cite{lambourne2021brepnet} face embeddings using the directed face-set distance $\mathrm{score}(Q, T) = \sum_i \min_j \|q_i - t_j\|_2$ with full stable sorting. Evaluated on 6 deterministic synthetic models, the pipeline recovers rank-1 exact self-matches ($\mathrm{score}=0$).

\section{Limitations and Conclusion}

\paragraph{Limitations.}
Quantitative numbers in this study rely on coarse category-proxy labels rather than human-annotated engineering substitutability; dual-annotator grading and arbitration for the calibration workbook are ongoing, so proxy rates must not be conflated with \texttt{nDCG@10}. Furthermore, V0.2 adds $\sim$15--20~ms CPU latency and 3,152~bytes/part of contour-cache storage (vs.\ 416~bytes/part for FAISS vectors).

\paragraph{Conclusion.}
We presented an open-source, two-stage 3D CAD retrieval system combining interpretable multi-modal descriptors (V0.1) with PCA-normalized symmetric Chamfer reranking (V0.2). On 50 benchmark queries, V0.1 achieves sub-10~ms search across 2,000 parts with 0.98 Top-1 proxy accuracy, balanced modality weighting raises 561-part \texttt{MRR@10} to 0.9045, strict $\pm 20\%$ OBB filtering cuts V0.2 latency by 40\% at 94\% coverage, and B-Rep machining consistency reranking lifts Top-5 proxy accuracy to 0.98 while reducing Top-5 hole-count MAE by 62\% without GPU dependencies. Future work will complete human \texttt{L3}--\texttt{L0} annotation, integrate self-supervised B-Rep contrastive embeddings, and scale the index toward 100,000 parts.

\clearpage
\onecolumn
\appendix
\setcounter{section}{0}
\renewcommand{\thesection}{A}
\refstepcounter{section}
\section*{Appendix A \quad Implementation and Reproducibility}
\label{app:impl}
\addcontentsline{toc}{section}{Appendix A: Implementation and Reproducibility}
\renewcommand{\thetable}{A\arabic{table}}
\setcounter{table}{0}
\setcounter{subsection}{0}

This appendix documents the implementation details behind Sections~3--5, covering exact sampling schemes, bin edges, block weights, fusion logic, cache validation, API contracts, verification runs on the public 561-part artifact, and storage scaling toward 100,000 parts.

\subsection{Descriptor Implementation Details}
Table~\ref{tab:a1} and Table~\ref{tab:a2} specify the exact construction and block weights of the 72-D Shape vector and 32-D B-Rep Feature vector. In the 32-D vector, the topology block contains $\log(1+\mathrm{faces})/5$, $\log(1+\mathrm{edges})/6$, $\min(\mathrm{edges}/\mathrm{faces}, 10)/10$, $\log(1+\mathrm{solids})/3$, $\log(1+\mathrm{cylinders})/4$, and $\log(1+\mathrm{tori})/4$. The cylinder block contains $\log(1+\mathrm{distinct\ radii})/3$, $r_{\max}/L$, $r_{\min}/L$, $r_{\mathrm{median}}/L$ (all three clipped at $1.0$), $\min(r_{\max}/r_{\min}, 20)/20$, and the inner-cylinder fraction.

\begin{table}[htbp]
  \centering
  \caption{Composition of the 72-D shape vector.}
  \label{tab:a1}
  \resizebox{\linewidth}{!}{%
  \begin{tabular}{lcll}
    \toprule
    Block & Dim. & Construction & Weight \\
    \midrule
    D2 distance histogram & 32 & 4,096 random point pairs; 32 bins over $[0, 3]$; count-normalized & 0.45 \\
    D1 radial histogram   & 16 & 1,024 centroid radii; 16 bins over $[0, 2]$; count-normalized & 0.20 \\
    A3 angle histogram    & 16 & 2,048 random triplets; 16 bins over $[0, \pi]$; count-normalized & 0.20 \\
    Global proportions    & 8  & PCA eigenvalue ratios (3), log aspect ratios (2), fill ratio, sphericity, $S/L$ & 0.45 \\
    Total                 & 72 & L2-normalized concatenation & --- \\
    \bottomrule
  \end{tabular}%
  }
\end{table}

\begin{table}[htbp]
  \centering
  \caption{Composition of the 32-D B-Rep feature vector.}
  \label{tab:a2}
  \resizebox{\linewidth}{!}{%
  \begin{tabular}{lcp{8.2cm}l}
    \toprule
    Sub-group & Dim. & Extracted quantities & Weight \\
    \midrule
    Analytic face counts & 7 & Fraction of plane / cylinder / cone / torus / sphere / B-spline / other faces & 0.35 \\
    Analytic face areas  & 7 & Surface-area fraction of each analytic type & 0.35 \\
    Topology             & 6 & log face and edge counts, edge/face ratio, solid count, cylinder and torus counts & 0.25 \\
    Cylinder statistics  & 6 & Distinct radii, $r_{\max}/L$, $r_{\min}/L$, $r_{\mathrm{median}}/L$, radius ratio, inner fraction & 0.25 \\
    Relative-radius histogram & 6 & $\mathrm{Radius} / L$ in six bins over $[0, 0.6]$ & 0.20 \\
    Total                & 32 & L2-normalized concatenation & --- \\
    \bottomrule
  \end{tabular}%
  }
\end{table}

\subsection{Retrieval Execution, Size Modes, and Contour Cache}
Algorithm~A1 summarizes the two-branch FAISS recall and deterministic fusion path. In \emph{strict} mode, surviving candidates receive $s_z = \mathrm{clip}(0.7 \cdot \exp(-2.2 \cdot e_{\max}) + 0.3 \cdot \min(V_q, V_c)/\max(V_q, V_c), 0, 1)$, where $e_{\max}$ is the largest relative OBB error. In \emph{scale-invariant} mode, $s_z = \exp(-1.4 \cdot \|\Delta v\|_2)$. If the V0.2 contour cache is absent at startup, V0.1 remains available while V0.2 returns HTTP~503 until built.

\begin{Verbatim}[frame=single,fontsize=\footnotesize,label={\textbf{Algorithm A1:} Retrieval and fusion path implemented in \texttt{search\_engine/searcher.py}}]
INPUT  q (indexed part or uploaded STEP), top_k, weights, size mode, version
w <- (w_shape, w_feature, w_size) / sum(weights)
K_rec <- min(N, max(10 * top_k, 250))
S <- shape_index.search(q_shape, K_rec)  # IndexFlatIP, cosine on unit vectors
F <- feature_index.search(q_feature, K_rec)
C <- union(S.ids, F.ids)
for each c in C:
    if c is the query and exclude_self: continue
    if category/subset filter fails: continue
    if strict size mode and any |c_i - q_i| / q_i > tol: continue
    s_s <- S.score[c] if present else dot(q_shape, shape[c])
    s_f <- F.score[c] if present else dot(q_feature, feature[c])
    s_z <- size_similarity(q, c, mode)
    total[c] <- w_s * s_s + w_f * s_f + w_z * s_z
sort C by (-total, part_id)              # deterministic tie-break
if version == "v02":
    C[0:30] <- contour_rerank(q, C[0:30]) # only the first 30 are refined
return C[0:top_k] with ranks 1..top_k
\end{Verbatim}

\subsection{System Modules, REST API, and Public Artifact Verification}
Tables~\ref{tab:a3}--\ref{tab:a5} document the repository modules, REST endpoints, public 561-part artifact contents, and archived Windows~11 verification runs (Python~3.12.5, \texttt{cadquery-ocp}~8.0.1.1.0, \texttt{faiss-cpu}~1.16.0, \texttt{FastAPI}~0.165.1, \texttt{trimesh}~5.2.2, CPU only); the supplementary single-session ablations in Tables~\ref{tab:ablation}--\ref{tab:brep_rerank} were executed on macOS CPU using the same codebase. Table~\ref{tab:a8} reports the byte-level storage footprint: 416~bytes/part for FAISS vectors ($\sim$83~MB at 100k parts, or $\sim$234~MB with metadata JSON) versus 3,152.3~bytes/part ($\sim$307~MB + digests at 100k parts) for the V0.2 contour cache. The sensitivity sweep, strict-size ablation, B-Rep reranking, and figure-generation scripts are archived at \texttt{paper/scripts/run\_paper\_experiments.py} and \texttt{paper/scripts/run\_supplementary\_experiments.py}.

\begin{table}[htbp]
  \centering
  \caption{Repository module map.}
  \label{tab:a3}
  \resizebox{\linewidth}{!}{%
  \begin{tabular}{lp{9.5cm}}
    \toprule
    Module & Responsibility \\
    \midrule
    \texttt{cad\_core/step\_analyzer.py} & Open CASCADE~\cite{opencascade2024} STEP read; OBB, $V$, $A$, fill, sphericity; B-Rep histograms; 72-D/32-D vectors; STL and 4-view PNG export. \\
    \texttt{search\_engine/indexer.py} & Parallel batch parsing (\texttt{ProcessPoolExecutor}); deterministic order; two \texttt{IndexFlatIP} indexes; persisted vectors and metadata. \\
    \texttt{search\_engine/searcher.py} & Two-branch recall, weight normalization, size modes, filters, geometric diff, V0.1/V0.2 dispatch, latency measurement. \\
    \texttt{search\_engine/contour\_reranker\_v02.py} & 128-point sampling; PCA alignment; symmetric Chamfer; cache build/load with SHA-256 manifest validation. \\
    \texttt{backend/app.py} & FastAPI~\cite{ramirez2024fastapi} endpoints, startup preload, static cache mounts, upload handling, 503 fallbacks. \\
    \texttt{frontend/index.html} & Zero-build Three.js~\cite{threejs2024} interface: sliders, V0.1/V0.2 switch, drag-and-drop upload, dual 3-D viewports, diff panel. \\
    \texttt{eval/}, \texttt{tests/}, \texttt{infra/} & Stratified manifests, 50-query assets, 2,000-part benchmark archive, 10 end-to-end tests, Conda/Docker descriptors. \\
    \bottomrule
  \end{tabular}%
  }
\end{table}

\begin{table}[htbp]
  \centering
  \caption{REST surface exposed by \texttt{backend/app.py}.}
  \label{tab:a4}
  \resizebox{\linewidth}{!}{%
  \begin{tabular}{llp{9.2cm}}
    \toprule
    Endpoint & Method & Purpose and notable fields \\
    \midrule
    \texttt{/api/stats} & GET & Index build statistics, category and subset counts, number of the 50 evaluation queries. \\
    \texttt{/api/parts} & GET & Browsable part list; filters subset, category, text query, \texttt{only\_eval\_50}, limit; returns mesh and thumbnail URLs. \\
    \texttt{/api/search} & POST & Search by \texttt{part\_id} with \texttt{w\_shape}/\texttt{w\_feature}/\texttt{w\_size}, \texttt{size\_mode}, tolerance, filters, \texttt{top\_k}, version (\texttt{v01}|\texttt{v02}). \\
    \texttt{/api/search\_upload} & POST & Multipart \texttt{.stp}/\texttt{.step} upload; parses with OCC, then searches; returns the uploaded query mesh URL. \\
    \texttt{/api/cache/*} & GET & Static STL, PNG, and index artifacts under the cache directory. \\
    \texttt{/} & GET & Single-page Three.js interface. \\
    \bottomrule
  \end{tabular}%
  }
\end{table}

\begin{table}[htbp]
  \centering
  \caption{Contents and verification runs on the public 561-part reproducibility artifact (2026-12-04).}
  \label{tab:a5}
  \resizebox{\linewidth}{!}{%
  \begin{tabular}{llp{7.8cm}}
    \toprule
    Check / Artifact & Result / Contents & Note \\
    \midrule
    STEP parsing and indexing & 561 / 561 (100\%), 0 failures & 10.16~s total; 18.11~ms per part including STL and 4-view PNG. \\
    Self-retrieval Top-1 & 50 / 50 (self-leak count: 0) & Link-integrity check only; self excluded from reported searches. \\
    Coarse category proxy & Top-1 0.84, Top-5 0.96 & 561-part cache, 50 queries; not comparable to 2,000-part Table~\ref{tab:three_way}. \\
    50-query top-50 export & 50 queries exported & Default V0.2: mean 28.6~ms, P95 29.7~ms, single CPU process. \\
    Unit and integration tests & 10 / 10 passed & Covers rotation/scale/translation invariance and reflection non-equivalence. \\
    Contour cache & 561 clouds ($561 \times 128 \times 3$) & Per-STL SHA-256 manifest verified at startup before serving V0.2. \\
    \bottomrule
  \end{tabular}%
  }
\end{table}

\begin{table}[htbp]
  \centering
  \caption{Storage footprint of the 561-part artifact.}
  \label{tab:a8}
  \resizebox{\linewidth}{!}{%
  \begin{tabular}{lccc}
    \toprule
    Component & Files & Total bytes & Bytes / part \\
    \midrule
    Vector indexes (\texttt{shape.faiss} + \texttt{feature.faiss}) & 2 & 233,466 & 416.2 \\
    Persisted vectors (\texttt{shape\_vectors.npy} + \texttt{feature\_vectors.npy}) & 2 & 233,632 & 416.5 \\
    Metadata (\texttt{parts\_meta.json}) & 1 & 845,799 & 1,507.7 \\
    Build statistics (\texttt{build\_stats.json}) & 1 & 221 & 0.4 \\
    Index directory total & 6 & 1,313,118 & 2,340.7 \\
    V0.2 contour cache (\texttt{points.npy} + \texttt{manifest.json}) & 2 & 1,768,463 & 3,152.3 \\
    \bottomrule
  \end{tabular}%
  }
\end{table}

\begin{Verbatim}[frame=single,fontsize=\footnotesize,label={\textbf{Commands:} verified on the public artifact}]
# 1) build the V0.2 contour cache once (561 clouds)
python -m search_engine.contour_reranker_v02 --cache-dir data_cache

# 2) run the ten end-to-end tests
python -m unittest discover -s tests -v

# 3) export the standard 50-query top-50 CSV and run paper ablation/plots
python search_engine/export_eval_csv.py
python paper/scripts/run_paper_experiments.py
python paper/scripts/run_supplementary_experiments.py

# 4) serve the web application (LAN sharing when host is 0.0.0.0)
python backend/app.py --host 0.0.0.0 --port 8000
\end{Verbatim}

\clearpage
\twocolumn
\bibliographystyle{unsrt}
\bibliography{references}

\end{document}